\pdfoutput=1
\documentclass[letterpaper, 10 pt, conference]{ieeeconf}
\IEEEoverridecommandlockouts
\usepackage[T1]{fontenc}
\usepackage[utf8]{inputenc}
\usepackage{amsmath,amssymb,mathtools}
\usepackage{graphicx}
\usepackage{booktabs,multirow,makecell,array,colortbl}
\usepackage{xcolor}
\usepackage{cite}
\usepackage{url}
\usepackage{etoolbox}
\definecolor{ourslink}{HTML}{0F766E}
\makeatletter
\let\NAT@parse\undefined
\makeatother
\usepackage[colorlinks=true,linkcolor=ourslink,citecolor=ourslink,urlcolor=ourslink,pdftitle={PhyRes: Retargeting Humanoid Motion for the Controller, Not the Pose},pdfauthor={Keyu Ji}]{hyperref}
\apptocmd{\thebibliography}{\footnotesize}{}{}
\makeatletter
\def\bstctlcite{\@ifnextchar[{\@bstctlcite}{\@bstctlcite[@auxout]}}
\def\@bstctlcite[#1]#2{\@bsphack\@for\@citeb:=#2\do{\edef\@citeb{\expandafter\@firstofone\@citeb}\if@filesw\immediate\write\csname #1\endcsname{\string\citation{\@citeb}}\fi}\@esphack}
\makeatother

\definecolor{oursrow}{HTML}{E6F2F0}

\newcommand{\ci}[2]{$[#1,\,#2]$}
\newcommand{\best}[1]{\textbf{#1}}
\newcommand{\bmath}[1]{{\bfseries\boldmath #1}}

\title{\LARGE \bf
PhyRes: Retargeting Humanoid Motion\\
for the Controller, Not the Pose
}

\author{Keyu Ji\\[2pt]
{\small BXI Robotics\;$\cdot$\;\href{mailto:j9038239@gmail.com}{j9038239@gmail.com}\;$\cdot$\;Project Page: \href{https://jkyovo.github.io/PhyRes/}{jkyovo.github.io/PhyRes}}%
\thanks{This work has been submitted to the IEEE for possible publication. Copyright may be transferred without notice, after which this version may no longer be accessible.}%
}

\makeatletter
\let\@oldmaketitle\@maketitle
\renewcommand{\@maketitle}{\@oldmaketitle%
  \vspace{-2pt}\begin{center}\includegraphics[width=\textwidth]{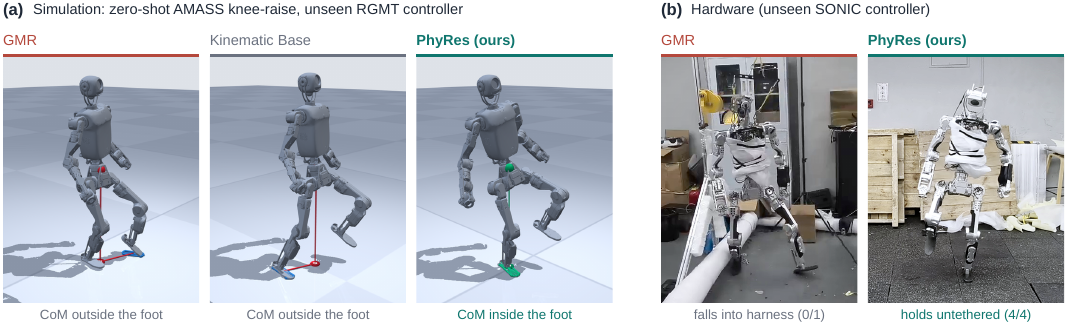}\end{center}%
  \vspace{-8pt}{\def\@captype{figure}\caption{Kinematic feasibility is not executability. (a)~Simulation under an unseen RL controller: for the same knee-raise from AMASS (never seen in training), the executed CoM (vertical beam) of GMR and of the kinematic retargeter Kinematic Base leaves the stance foot (red), whereas the pre-compensated PhyRes command keeps it inside (green). (b)~Zero-shot hardware deployment under a second unseen controller: GMR falls into the safety harness, while PhyRes holds the single-leg balance in all untethered trials. All trials and six simulated motions are shown in the supplementary video.}\label{fig:teaser}}\vspace{2pt}}
\makeatother
\begin{document}
\bstctlcite{IEEEexample:BSTcontrol}

\maketitle
\setcounter{figure}{1}
\thispagestyle{empty}
\pagestyle{empty}

\begin{abstract}
A humanoid commanded into a perfectly balanced single-leg pose can still fall: the compliant whole-body controller that tracks the command never reaches it, but sags under gravity and carries the executed center of mass (CoM) off the stance foot. We argue that the command that keeps the \emph{executed} robot balanced is neither the kinematic pose targeted by retargeters nor the executed state imitated by distillation-based methods, but a \emph{pre-compensated} command that deliberately biases the reference against controller sag. We learn this command as a lightweight residual (PhyRes, +104k parameters) on top of a frozen causal kinematic retargeter, leaving the downstream controller untouched. A balance head is trained by short-horizon backpropagation through a frozen world model of the controller, whose zero-order bias is periodically re-anchored to physics rollouts; self-collisions are then resolved in a second stage with balance weights frozen. Across six simulation suites, PhyRes cuts walking slip by up to 59.5\% and severe self-collisions by over \bmath{$50\times$} while preserving human motion fidelity and streaming at \bmath{$>100$}~Hz on a CPU, matches or improves upon offline trajectory optimization, and transfers zero-shot to three unseen reinforcement-learning controllers, two public motion datasets, and a physical humanoid, where it completes 7/7 single-leg balance trials (4/4 untethered) on a motion that makes the kinematic baseline fall.
\end{abstract}

\section{INTRODUCTION}
\label{sec:intro}

Why does a humanoid that is commanded into a perfectly balanced single-leg pose still fall? In streaming retargeting, the front end of whole-body teleoperation, 50~Hz human motion is mapped frame by frame to joint commands that a closed-loop whole-body controller tracks~\cite{he2024omnih2o,fu2024humanplus,ze2025twist}. Centering the commanded CoM over the stance foot shrinks its kinematic overhang to 0.05~cm, yet the \emph{executed} CoM still overhangs the foot by 7.76~cm (Section~\ref{sec:diagnosis}). The reason is that a compliant controller never reaches the commanded pose: under gravity it \emph{sags}, and the sag carries the CoM off the support polygon (Fig.~\ref{fig:teaser}a). Kinematic feasibility is not executability.

Existing paradigms differ in \emph{which target} they regress toward, and each target is wrong in a characteristic way. Kinematic and trajectory-optimization retargeters (GMR~\cite{araujo2025gmr}, PyRoki~\cite{kim2025pyroki}, OmniRetarget~\cite{yang2025omniretarget}, ROTO~\cite{liao2026roto}) target the kinematic pose $r_{\mathrm{kin}}$; they enforce geometric and contact constraints, but ignore controller compliance, and the strongest of them optimize offline over whole clips. Execution-supervised retargeters (Exec-Distill~\cite{he2024h2o,he2024omnih2o}, NMR~\cite{zhao2026nmr}, SMR~\cite{gu2026smr}) target the executed state $q^*$ of surviving RL rollouts; since executed states lag the commands that produced them, imitating them feeds the lag back into the command stream. Co-optimization (ReActor~\cite{muller2026reactor}) sidesteps the question by retraining the controller, which is unavailable when the controller is a fixed, black-box policy.

We argue that the right target is a third object: the \emph{pre-compensated command} $r^*$ that, once sagged by the controller, yields a balanced executed state. $r^*$ is in general kinematically \emph{unbalanced} (Section~\ref{sec:diagnosis}), so it can be neither read off a kinematic solver nor imitated from execution logs; it has to be found through the closed loop. PhyRes learns $r^*$ as a small residual on a frozen pretrained causal retargeter (Kinematic Base), which already encodes natural human style. A balance head is trained by backpropagating through a frozen differentiable world model of the controller, whose bias is periodically re-anchored to physics rollouts so that the surrogate cannot drift; self-collisions are then removed by a second, decoupled stage with balance weights frozen. Our contributions are:
\begin{enumerate}
  \item \textbf{A closed-loop account of retargeting failure.} We show that kinematic centering leaves a large executed CoM error under a compliant controller, that execution supervision imitates the sagged state instead of the command that produces it, and that a world-model surrogate optimized without correction hallucinates low slip (Section~\ref{sec:diagnosis}).
  \item \textbf{Learning pre-compensated commands through a frozen controller.} A residual trained by world-model backpropagation with periodic zero-order bias re-anchoring, followed by frozen-balance collision tuning, learns $r^*$ without modifying either the kinematic prior or the controller (Section~\ref{sec:method}).
  \item \textbf{Evidence of a controller-agnostic correction.} The frozen residual improves balance, contact, and self-collision safety over causal baselines, matches or improves upon offline optimization, and transfers zero-shot to three unseen controllers, two public datasets, and real hardware (Section~\ref{sec:exp}).
\end{enumerate}

\section{RELATED WORK AND PROBLEM FORMULATION}
\label{sec:related}

\subsection{Related Work}
\textbf{Retargeting.} Classical humanoid retargeting enforces geometric, CoM, or zero-moment-point (ZMP) constraints~\cite{gleicher1998retargetting,vukobratovic2004zmp,kajita2003preview,koenemann2014realtime,ayusawa2017retargeting}. Recent solvers (GMR~\cite{araujo2025gmr}, PyRoki~\cite{kim2025pyroki}, OmniRetarget~\cite{yang2025omniretarget}, ROTO~\cite{liao2026roto}) strengthen joint and contact feasibility; ROTO and PyRoki optimize offline over complete clips, while frame-wise GMR is causal but compliance-blind.

\textbf{Physics-based tracking and execution supervision.} Whole-body RL trackers~\cite{peng2018deepmimic,yuan2020rfc,luo2023perpetual,he2024h2o,he2024omnih2o,fu2024humanplus,cheng2024exbody,he2024hover,ji2024exbody2,ze2025twist,chen2025gmt,liao2025beyondmimic,he2025asap,luo2025sonic,holomotion2026} absorb part of the embodiment gap, and retargeters supervised by executed rollouts (NMR~\cite{zhao2026nmr}, SMR~\cite{gu2026smr}) or co-trained with the controller (ReActor~\cite{muller2026reactor}) close more of it. PhyRes instead keeps both the retargeter and the controller frozen and corrects the command.

\textbf{Residual and model-based policy learning.} Learning a residual on top of a fixed prior policy is established in manipulation~\cite{silver2018residual,johannink2019residual}; we apply it in \emph{command} space, upstream of a black-box controller. Differentiable world models provide short-horizon gradients~\cite{wu2022daydreamer,hansen2024tdmpc2,xu2022shac,liao2026supermimic} but suffer from contact-gradient variance~\cite{suh2022differentiable} and model exploitation~\cite{janner2019mbpo}. Our re-anchoring follows the idea of correcting an inaccurate model with real rollouts~\cite{abbeel2006inaccurate} and of iterative data aggregation~\cite{ross2011reduction,levine2013gps}; it differs in applying per-clip zero-order bias cancellation under a fixed gradient budget, with an outcome-tiered trust region (Section~\ref{sec:training}). Unlike SuperMimic~\cite{liao2026supermimic}, which trains the controller through its world model, we freeze controller and world model and optimize only the upstream residual.

\subsection{Causal Interface and Problem Statement}
We target a 29-DoF biped at $f_s = 50$~Hz ($\Delta t = 0.02$~s). Streaming human motion (SMPL-X~\cite{pavlakos2019smplx}, BVH, or VR) supplies 14 keypoints $h_t = (p^h_t, q^h_t)$. The frozen Kinematic Base $\pi_0$ is a 3.93M-parameter causal spatiotemporal Transformer retargeter pretrained on 146k motion clips; it is exactly PhyRes without the residual module, so comparing the two isolates the residual. From recent human and robot history, it outputs $r_{0,t} = (\phi^{\mathrm{root}}_t, q^{\mathrm{ref}}_t) \in \mathbb{R}^{35}$ (6-D root orientation and 29 joint angles; root translation is reconstructed from stance-foot contact). During training, a frozen 50~Hz SuperMimic controller $\pi_{\mathrm{track}}$ and its frozen dynamics world model $F_W$~\cite{liao2026supermimic} close the loop, with MuJoCo rollouts $F_M$~\cite{todorov2012mujoco} as ground truth. Given residual-augmented commands $\hat{r} \triangleq r_0 \oplus r_\psi$, we optimize $\psi$ to minimize closed-loop balance error, foot slip, stance-sole tilt, and self-collision while bounding human end-effector (EE) drift $D_{\mathrm{human}}(\hat{r}) \le B_h$ and command roughness $D_{\mathrm{smooth}}(\hat{r}) \le B_s$.

\section{WHY EXECUTABILITY $\neq$ KINEMATIC FEASIBILITY}
\label{sec:diagnosis}

Before proposing a fix, we measure why commands fail in closed loop. Three observations, taken on the training pool and the held-out suites of Section~\ref{sec:exp}, each motivate one design choice in Section~\ref{sec:method}.

\bmath{Observation 1: compliance sag.} Consider quasi-static single-leg stance with a locally differentiable equilibrium map $r \mapsto q^*(r)$ from command to executed configuration, and CoM Jacobian $J_c = \partial c_{xy}/\partial q$. A compliant controller leaves a steady-state sag $e_{\mathrm{ss}}(r) \triangleq q^*(r) - q_{\mathrm{cmd}}(r) \neq 0$, so a kinematically centered command $r_{\mathrm{kin}}$ ($c_{xy}(r_{\mathrm{kin}}) = c_{\mathrm{foot}}$) executes with a CoM offset $\approx J_c e_{\mathrm{ss}}(r_{\mathrm{kin}})$. Centering the \emph{executed} CoM requires a command biased against the sag:
\begin{equation}
\label{eq:invbias}
  r^* \approx r_{\mathrm{kin}} - \tilde{J}^{\dagger} J_c\, e_{\mathrm{ss}}(r_{\mathrm{kin}}),
  \qquad \tilde{J} \triangleq J_c\, \partial q^*/\partial r.
\end{equation}
Hence $c_{xy}(r^*) \neq c_{\mathrm{foot}}$: the pre-compensated command is kinematically off-balance by construction. Empirically, centering the forward-kinematics (FK) CoM of the reference reduces its overhang from 12.49 to 0.05~cm on hard single-leg clips, yet \textbf{7.76~cm} of executed overhang remains in MuJoCo, and foot slip more than doubles. Because $\pi_{\mathrm{track}}$ is a black-box RL policy rather than a PD loop, $q^*(r)$ has no closed form and depends on contact state, so a textbook gravity feed-forward is not available; $r^*$ must be found through the closed loop.

\bmath{Observation 2: execution supervision imitates $q^*$, not $r^*$.} Distilling executed states trains the retargeter to output where the robot \emph{ended up}, i.e., $q^*$, which is already sagged and delayed. The resulting commands lift the stance toes and tilt the sole: Exec-Distill raises stance-sole tilt from $2.99^\circ$ (Kinematic Base) to $12.48^\circ$ and sole height span from 0.68 to 3.29~cm on Hard-33 (Table~\ref{tab:ablation}).

\bmath{Observation 3: an uncorrected surrogate hallucinates low slip.} Around an anchor policy $r^{(k)}$, the world-model error splits into a zero-order offset and a local drift, $y_W(r) - y_M(r) = b_k + \epsilon_k(r)$ with $\epsilon_k(r^{(k)}) = 0$. On the 2,400-clip training pool, removing $b_k$ lowers the CoM-margin mean absolute error from 0.83 to \textbf{0.09~cm}, after which the drift grows roughly linearly ($\hat{L}_\epsilon \approx 0.67$~cm/deg of command change). Without refreshing $b_k$, the optimizer exploits the surrogate: the world model predicts \emph{lower} slip than Kinematic Base ($-0.36$~cm/s) while the true MuJoCo slip rises to \textbf{4.61~cm/s} ($|b_{\mathrm{slip}}| = 5.59$~cm/s). Extrapolated-CoM (XCoM)~\cite{hof2005condition,pratt2006capture} objectives amplify static CoM sensitivity by $7.9\times$ over a 4-step horizon, calling for a tight local trust region.

\section{METHOD: LEARNING PRE-COMPENSATED RESIDUALS}
\label{sec:method}

\begin{figure*}[t]
  \centering
  \includegraphics[width=\textwidth]{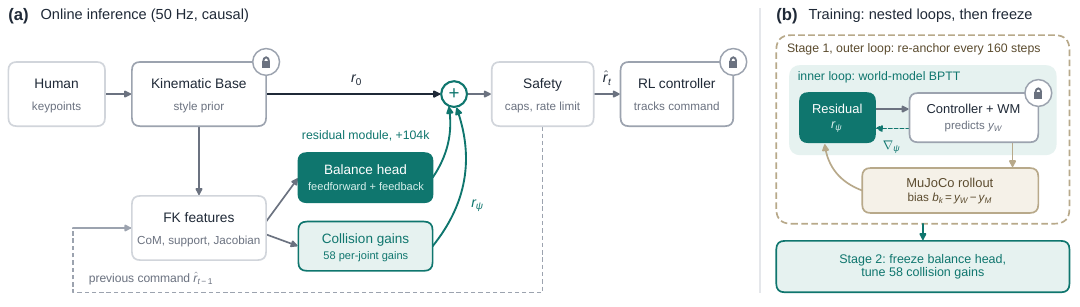}
  \caption{PhyRes overview. (a)~At run time, a residual $r_\psi$ computed from analytic FK features of the frozen Kinematic Base output $r_0$ is added to $r_0$ and passed through a deterministic safety filter to the frozen RL controller. (b)~Stage~1 trains the balance head by backpropagation through a frozen controller--world-model pair (inner loop), re-anchoring the world-model bias to MuJoCo rollouts every 160 steps (outer loop); Stage~2 freezes the balance head and tunes 58 collision gains.}
  \label{fig:pipeline}
\end{figure*}

PhyRes maps the observations to design choices (Fig.~\ref{fig:pipeline}): the kinematic prior is frozen and corrected by a residual (Obs.~1--2); the residual is trained through the closed loop with a re-anchored surrogate (Obs.~3); and self-collision is handled by a separate stage so that it cannot interfere with balance.

\subsection{Residual Architecture}

\textbf{Balance head (feedforward + feedback).} At each step, one analytic FK pass on $r_{0,t}$ yields link CoMs $c_n$ with mass fractions $m_n/M$, the whole-body CoM $c$, a 7-capsule stance-foot support hull, and the pelvis-frame XCoM $\xi_t = c_{xy,t} + \tau_t v^{\mathrm{com}}_{xy,t}$ ($\tau_t = \sqrt{c_{z,t}/g}$), summarized as 20-D yaw-invariant features $\phi_{\mathrm{base},t}$. With joint origins $p_j$, world axes $a_j$, descendant mask $D_{j,n}$, nearest hull vertex $p_v$, inward normal $n_{\mathrm{in}}$, and stance-ancestor indicator $\alpha_j$, the stance-margin gradient over 29 joints and pelvis roll/pitch, $g_{31} = \partial m_{\mathrm{st}} / \partial (q, \theta^{\mathrm{roll/pitch}}_{\mathrm{pelvis}})$, is available in closed form:
\begin{align}
\label{eq:jac}
  \frac{\partial c}{\partial q_j} &= a_j \times \sum_n D_{j,n}\frac{m_n}{M}(c_n - p_j), \nonumber\\
  \frac{\partial p_v}{\partial q_j} &= \alpha_j\, a_j \times (p_v - p_j),
\end{align}
with $\partial n_{\mathrm{in}}/\partial q_j = \alpha_j(a_j \times [n_{\mathrm{in}}^\top,0]^\top)_{xy}$. Its normalized direction $\hat{J}_{\mathrm{base},t}$ fades to zero when the CoM is safely inside the foot ($m_{\mathrm{st},t} \ge 2$~cm). A feedforward multilayer perceptron (MLP) reads $(\phi_{\mathrm{base},t}, \hat{J}_{\mathrm{base},t})$ and an 8-frame history; a zero-initialized feedback MLP reads the previous output geometry, its shift from $\phi_{\mathrm{base},t}$, the previous residual, and $\hat{J}_{\mathrm{out},t-1}$. Arm counterbalance is enabled only under severe imbalance through a $C^1$ Hermite gate on base overhang ($s = \mathrm{clip}((d_{\mathrm{over}} - 7.5\,\mathrm{cm})/5.5\,\mathrm{cm}, 0, 1)$, $g_{\mathrm{arm}} = s^2(3 - 2s)$), leaving everyday gestures untouched.

\textbf{Decoupled self-collision ($O(P)$, +58 parameters).} All 28 collision capsules and 332 non-adjacent pairs are parsed from the robot description, reproducing MuJoCo penetration depths exactly. For each of the $P$ penetrating pairs $p$ (links $A, B$, depth $d_p>0$, contact point $x_p$, normal $\hat{n}_p$), a closed-form damped Gauss--Newton step is summed independently:
\begin{align}
\label{eq:sc}
  J_{p,j} &= (D_{j,A} - D_{j,B})\,\hat{n}_p^\top \big(a_j \times (x_p - p_j)\big), \nonumber\\
  \Delta q^{\mathrm{GN}}_{\mathrm{sc}} &= \textstyle\sum_{d_p>0} d_p\,(\|J_p\|_2^2 + \lambda)^{-1} J_p,
\end{align}
and scaled by 58 learned per-joint gains $w^{\mathrm{ff}}, w^{\mathrm{fb}} \in [0.15, 1.80]^{29}$ applied to the base and output configurations: $\tilde{u}_t = \tilde{u}_{\mathrm{bal},t} + w^{\mathrm{ff}} \odot \Delta q^{\mathrm{GN}}_{\mathrm{sc}}(\text{base}) + w^{\mathrm{fb}} \odot \Delta q^{\mathrm{GN}}_{\mathrm{sc}}(\text{out})$. On collision-free frames the branch outputs exactly zero.

\textbf{Safety filter.} The merged residual is clipped per channel ($\pm 14^\circ$ leg/waist, $\pm 8^\circ$ gated arms, $\pm 7.5^\circ$ pelvis tilt), projected onto a 29-DoF root-mean-square (RMS) ball ($5^\circ$), smoothed by a rate-limited critically damped second-order ordinary differential equation (ODE) filter ($f_c = 4.5$~Hz, $100^\circ$/s), and clamped to joint limits. On any fault or frame overrun ($>20$~ms) the residual target is set to zero and decays to $\pi_0$ within 0.24~s.

All constants above were set once on the training pool and are unchanged across every experiment and controller.

\subsection{Re-Anchored Two-Stage Training}
\label{sec:training}

\textbf{Stage 1: balance head (104,348 parameters).} We sample 2,400 stratified single-leg clips from 333 training actors, disjoint from all 87 held-out actors. After a short leg/waist warm start, we run $K = 6$ rounds of 160 backpropagation-through-time (BPTT) steps (960 steps, batch 128, exponential moving average [EMA] 0.98). Each round $k \ge 2$ first replays all clips in GPU MuJoCo under the current anchor $r^{(k)}$, refreshing closed-loop initial states and the per-clip bias over six observables $y = [m_{\mathrm{late}}, m_{\mathrm{early}}, z_{\mathrm{swing}}, z_{\mathrm{st}}, v_{\mathrm{slip}}, z_{\min}]^\top$ (CoM margins before and after lift-off, swing clearance, stance height, contact slip, minimum foot height):
\begin{equation}
\label{eq:reanchor}
  b_k = y_W(r^{(k)}) - y_M(r^{(k)}), \qquad
  \hat{y}_k(r_\psi) = y_W(r_\psi) - b_k,
\end{equation}
with slip and penetration taken as $[\hat{y}_{k,\mathrm{slip}}]_+$ and $[-\hat{y}_{k,z_{\min}}]_+$. The same rollouts partition clips into budget-solved ($\mathcal{B}$, meeting balance plus slip/penetration/EE budgets), balance-only ($\mathcal{S}\setminus\mathcal{B}$), and unsolved sets, which define an outcome-tiered trust region around the anchor,
\begin{equation}
\label{eq:prox}
  \mathcal{L}_{\mathrm{prox}}^{(k)} = \lambda_{\mathrm{prox}}^{(k)}\,\mathbb{E}_i\Big[w_i \big\|(r_\psi - r^{(k)})/\sigma_r\big\|_2^2\Big],
\end{equation}
with $w_i = 3.5$, $2.0$, $0.8$ for the three sets, $\sigma_r = 0.035$~rad, and $\lambda_{\mathrm{prox}}^{(k)}$ annealed over rounds; borderline clips are sampled more often. Solved motions stay anchored while unsolved ones keep freedom to improve. Each BPTT update minimizes
\begin{align}
\label{eq:s1loss}
  \mathcal{L}_{\mathrm{S1}}^{(k)} &= \mathcal{L}_{\mathrm{WM}}^{(k)}(\hat{y}_k) + \lambda_c\mathcal{L}_{\mathrm{cmd}} + \lambda_f\mathcal{L}_{\mathrm{flat}} \nonumber\\
  &\quad + \mathcal{L}_{\mathrm{EE}} + \mathcal{L}_{\mathrm{prox}}^{(k)} + \mathcal{L}_{\mathrm{sm}} + \lambda_z\mathcal{L}_{\mathrm{zero}},
\end{align}
where $\mathcal{L}_{\mathrm{WM}}^{(k)}$ applies Huber penalties to bias-cancelled margins, clearances, slip, and penetration under delay and dynamics randomization; $\mathcal{L}_{\mathrm{cmd}}$ and $\mathcal{L}_{\mathrm{flat}}$ regularize command CoM/XCoM and stance-sole height span and tilt; $\mathcal{L}_{\mathrm{EE}}$ bounds wrist/ankle drift from Kinematic Base; $\mathcal{L}_{\mathrm{zero}}$ keeps residuals near zero on ordinary motions; and $\mathcal{L}_{\mathrm{sm}}$ penalizes residual velocity, acceleration, and magnitude. Stage~1 takes 33.0~min on one RTX~4090, of which each MuJoCo refresh adds 3.6~min.

\textbf{Stage 2: frozen-balance self-collision (58 parameters, 1.7~min).} With all Stage-1 weights frozen, we optimize $(w^{\mathrm{ff}}, w^{\mathrm{fb}})$ for 220 steps on colliding and collision-free windows,
\begin{equation}
\label{eq:s2loss}
  \mathcal{L}_{\mathrm{S2}} = \mathcal{L}_{\mathrm{sc}}^{332} + 1.5\mathcal{L}_{\mathrm{CoM}} + 2.0\mathcal{L}_{\mathrm{flat}}' + \mathcal{L}_{\mathrm{reg}},
\end{equation}
penalizing peak and total penetration over all 332 pairs (8~mm margin) while $\mathcal{L}_{\mathrm{CoM}}$ and $\mathcal{L}_{\mathrm{flat}}'$ preserve Stage-1 CoM and stance contact.

\section{EXPERIMENTAL EVALUATION}
\label{sec:exp}

\begin{table*}[t]
\centering
\caption{Core Closed-Loop Comparison Across Five Held-Out and External Benchmarks, Necessity Controls, and 3-Seed Stability}
\label{tab:main}
\footnotesize
\setlength{\tabcolsep}{2.8pt}
\renewcommand{\arraystretch}{0.86}
\resizebox{\textwidth}{!}{%
\begin{tabular}{@{}lrrrrrrrrrr@{}}
\toprule
& \multicolumn{4}{c}{\textbf{Unseen Hard-33 (+2 Ret.)}} & \multicolumn{2}{c}{\textbf{Ordinary-40}} & \textbf{Perturb.} & \textbf{Ctrl.\ B} & \multicolumn{2}{c}{\textbf{Ext-BVH (115.8\,s)}} \\
\cmidrule(lr){2-5}\cmidrule(lr){6-7}\cmidrule(lr){8-8}\cmidrule(lr){9-9}\cmidrule(lr){10-11}
Method & \makecell[r]{Nom / Dual\\S/B (/33)} & \makecell[r]{Over\\(cm) $\downarrow$} & \makecell[r]{In / Slip\\(\%/cm/s)} & \makecell[r]{EE / Edit\\(cm/$^\circ$)} & \makecell[r]{HumEE\\(cm) $\downarrow$} & \makecell[r]{WalkSl\\(cm/s) $\downarrow$} & \makecell[r]{/99 $\cdot$ Ov\\(cm)} & \makecell[r]{S/B $\cdot$ Ov\\(cm)} & \makecell[r]{Over\\(cm) $\downarrow$} & \makecell[r]{In / Slip\\(\%/cm/s)} \\
\midrule
GMR (Vanilla IK)~\cite{araujo2025gmr} & 1/1 $\cdot$ 1/1 & 9.56 & 3.6 / 4.59 & \best{4.41} / --- & \best{3.75} & 24.99 & 3 $\cdot$ 9.67 & 1/--- $\cdot$ 13.15 & 5.20 & 29.5 / 2.72 \\
ROTO (Offline SQP)$^\star$~\cite{liao2026roto} & 8/4 $\cdot$ 7/4 & 4.37 & 19.1 / \best{1.25} & 7.04 / --- & 6.16 & 12.69 & 24 $\cdot$ 4.69 & 1/--- $\cdot$ 5.73 & --- & --- \\
Kinematic Base (0) & 0/0 $\cdot$ 0/0 & 7.64 & 1.5 / 2.98 & 6.18 / 0.00 & 5.53 & 16.02 & 3 $\cdot$ 7.85 & 0/0 $\cdot$ 8.45 & 10.64 & 6.5 / 4.30 \\
Direct-WM$^\dagger$ (full) & 2/1 $\cdot$ --- & 5.40 & 9.9 / 3.07 & 6.74 / --- & 5.53 & 20.13 & --- & --- & --- & --- \\
Full-Distill (full) & 9/7 $\cdot$ 9/7 & 4.55 & 27.6 / 3.08 & 6.44 / 2.55 & 5.36 & 13.20 & 24 $\cdot$ 5.04 & 3/3 $\cdot$ 6.95 & 9.41 & 14.3 / 5.02 \\
Exec-Distill (full) & 13/6 $\cdot$ 12/6 & 3.11 & 43.0 / 3.79 & 6.94 / 4.96 & 6.05 & 19.64 & 41 $\cdot$ 3.46 & \best{8}/3 $\cdot$ 4.38 & 6.42 & 9.8 / \best{2.17} \\
\midrule
Classical CoM-IK (0 learn) & 15/0 $\cdot$ 14/0 & 1.15 & \best{48.0} / 11.14 & 10.97 / 1.45 & 14.52{\scriptsize(2f)} & 20.28 & \best{54} $\cdot$ 1.22 & 7/0 $\cdot$ \best{3.01} & --- & --- \\
No-WM (+104.4k) & \best{17}/9 $\cdot$ \best{16}/5 & \best{1.11} & 46.8 / 4.96 & 6.59 / 3.48 & 5.52 & 12.48 & 53 $\cdot$ \best{1.20} & \best{8/6} $\cdot$ 3.39 & \best{3.41} & \best{31.7} / 6.17 \\
PhyRes w/o SC (+104.3k) & 16/9 $\cdot$ \best{16/9} & 1.66$^*$ & 47.3 / 2.26 & 5.91$^*$/\best{2.10}$^*$ & 5.30 & 10.92 & 40 $\cdot$ 2.07 & 7/\best{6} $\cdot$ 3.91 & 4.78 & 25.9 / 2.56 \\
\rowcolor{oursrow}[0pt][0pt]\textbf{PhyRes (Ours, +104.4k)} & 16/\best{10} $\cdot$ 14/8 & 1.70$^*$ & 47.4 / 2.52 & 5.99$^*$/2.21$^*$ & 5.30 & \best{10.11} & 43 $\cdot$ 2.03 & 7/\best{6} $\cdot$ 3.98 & 4.78 & 25.9 / 2.56 \\
\rowcolor{oursrow}[0pt][0pt]\bmath{PhyRes (3-seed $\mu{\pm}\sigma$)} & 15.3/10.0 $\cdot$ 14.7/9.3 & 2.16{\scriptsize$\pm$.41} & 45.4 / 2.88 & 5.87{\scriptsize$\pm$.11} / --- & 5.28{\scriptsize$\pm$.14} & 11.5{\scriptsize$\pm$2.2} & 39.3 $\cdot$ 2.61 & 6.3/5.3 $\cdot$ 4.48 & 6.54{\scriptsize$\pm$1.5} & 18.7{\scriptsize$\pm$6.9} / --- \\
\bottomrule
\end{tabular}}
\vspace{1.5pt}
\parbox{\textwidth}{\scriptsize S/B: strict/budget passes; In: inside-support \%; (2f): 2 falls; WalkSl: walking slip. $^*$Actor-clustered 95\% CI vs.\ Exec-Distill excludes 0 (Table~\ref{tab:ext182}); $N{=}33$ McNemar $p{=}0.388$/$0.453$. $^\star$Offline SQP (25.3~s/clip). $^\dagger$Halted early.}
\end{table*}

If pre-compensated commands are the right target, four predictions follow, which we test in turn: \textbf{(H1)}~pre-compensated residuals improve balance, contact, and self-collision jointly where existing paradigms trade them off; \textbf{(H2)}~re-anchoring, not training length, suppresses surrogate slip bias; \textbf{(H3)}~freezing balance weights removes the balance--collision conflict; and \textbf{(H4)}~the learned correction transfers across controllers, datasets, and hardware.

\subsection{Benchmarks, Baselines, and Protocol}
All methods share a locked, actor-disjoint MuJoCo ($\mu = 0.8$) protocol over six suites: (1)~\textbf{Unseen Hard-33 (+2 Ret.)}: 33 demanding single-leg clips plus 2 retention clips from 5 held-out actors; the suite is deliberately hard, and the frozen Kinematic Base passes none of its clips; (2)~\textbf{Ordinary-40}: 40 everyday walk, turn, idle, and reach clips from 11 actors; (3)~\textbf{Perturbations} ($33\times 3$: $\mu = 0.45$, CoM shift, encoder bias); (4)~\textbf{Controller~B}, an unseen controller with 900~ms lookahead; (5)~\textbf{External BVH}, an unseen 115.8~s choreography; and (6)~\textbf{External-182}: 182 SMPL rollouts (91 recordings and their mirrors, 80 unseen actors, 60,476 frames). A \emph{strict pass} requires completion, $<0.5$~cm overhang, and $\ge 50\%$ inside-support time; a \emph{budget pass} additionally caps slip, penetration, and human EE relative to Kinematic Base; \emph{Dual} requires passing both nominally and with $+20$~ms delay. We report the pre-specified seed (2026) and 3-seed $\mu \pm \sigma$ (2026--2028), with paired Wilcoxon tests and 10,000-resample bootstrap CIs clustered over recordings and actors.

Every retargeter except offline ROTO streams causally with zero future human frames; multi-frame controllers (SuperMimic/SONIC/HoloMotion 200~ms lookahead, RGMT $\pm 200$~ms window, Controller~B 900~ms) read identical buffered windows for all methods. Internal baselines are Kinematic Base, end-to-end world-model fine-tuning of the backbone (Direct-WM), offline teacher distillation (Full-Distill), execution-state distillation (Exec-Distill), a zero-learning \textbf{Classical CoM-IK} baseline that applies the analytic Jacobian of Eq.~\eqref{eq:jac} and capsule repulsion directly (the classical CoM-constrained correction~\cite{koenemann2014realtime}), and the same residual trained without dynamics (No-WM). External baselines are unmodified GMR~\cite{araujo2025gmr} (default calibration, no post-processing) and the official offline SQP ROTO~\cite{liao2026roto} (25.3~s/clip; 69.9~ms/frame).

\subsection{(H1) Core Closed-Loop Performance and Necessity Controls}
\textbf{Every baseline fails along some physical axis.} Across the five core suites (Table~\ref{tab:main}), GMR preserves raw kinematic EE, but passes 1/33 Hard-33 clips, slips at 24.99~cm/s on everyday walking, and produces hundreds of self-collision frames deeper than 1~cm. PhyRes cuts its walking slip by \textbf{59.5\%} and its severe self-collisions by $52\times$ (Hard-33: 9 vs.\ 469 frames) to $680\times$ (Ordinary-40: 2 vs.\ 1,361). Offline ROTO clears hard-suite geometry but ignores compliance: streaming PhyRes, $7.5\times$ faster per frame and without the 25.3~s solve, doubles its Hard-33 passes (16/10 vs.\ 8/4) and leads under perturbations, Controller~B, and everyday walking. Against Exec-Distill, binary Hard-33 counts are not significantly different at $N = 33$ (McNemar $p > 0.38$), but continuous actor-clustered metrics and External-182 (Table~\ref{tab:ext182}) show consistent gains: 45.3\% lower overhang, 55.4\% smaller joint edits, an order of magnitude smaller everyday arm edits ($0.36^\circ$ vs.\ $4.10^\circ$), and \textbf{48.5\%} lower walking slip.

\textbf{Both learning and closed-loop dynamics are necessary.} Classical CoM-IK lowers static overhang but fails every budget test (0/33), slips at 11.14~cm/s, and falls on Ordinary-40 and External-182. No-WM reaches the lowest static overhang, but only by over-editing joints (+57.5\%); the benefit of the world model is robustness rather than static overhang: PhyRes raises Dual budget passes from 5 to 8, halves Hard-33 slip (2.52 vs.\ 4.96~cm/s), lowers everyday walking slip (10.11 vs.\ 12.48~cm/s), and reduces External BVH slip $2.4\times$ (2.56 vs.\ 6.17~cm/s).

\subsection{(H2) Fixed-Budget Re-Anchoring}
\label{sec:reanchor}

\begin{figure*}[t]
  \centering
  \includegraphics[width=\textwidth]{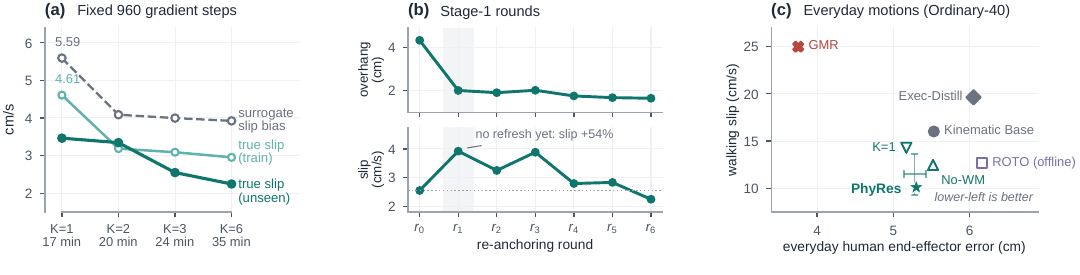}
  \caption{Re-anchoring and everyday trade-offs. (a)~With BPTT steps fixed at 960, increasing the number of MuJoCo refreshes $K$ lowers the surrogate slip bias $|b_{\mathrm{slip}}|$ and the true slip on the 2,400 training clips and on unseen Hard-33 (wall-clock in min, one RTX~4090). (b)~Round-by-round Stage~1 ($K = 6$): overhang drops after the first round; slip first spikes by 54\% because round $r_1$ precedes any refresh, then trends downward after re-anchoring (dotted line: $r_0$). (c)~Ordinary-40: PhyRes (star, 3-seed $\mu \pm \sigma$) attains the lowest walking slip at moderate EE cost; hollow markers are ablations of PhyRes.}
  \label{fig:reanchor_pareto}
\end{figure*}

To separate re-anchoring from training length, we fix BPTT updates at 960 (same seed and Stage~2) and vary only the number of MuJoCo refreshes $K \in \{1, 2, 3, 6\}$ (Fig.~\ref{fig:reanchor_pareto}a). Without refreshing ($K = 1$, 16.6~min), surrogate slip bias reaches 5.59~cm/s and true training slip 4.61~cm/s. More refreshes lower both monotonically (to 3.92 and 2.95~cm/s at $K = 6$, 34.8~min) and raise unseen Hard-33 inside-support time from 37.9\% to 47.4\%, while reducing Hard-33 slip by 35\% (3.46 to 2.24~cm/s), everyday walking slip by 29.3\% (14.29 to 10.11~cm/s), and Controller~B slip by 39.2\%. Dual budget passes peak at $K = 3$ (11/33) and are 8/33 at $K = 6$: Stage-2 arm clearance moves 2--3 borderline clips by 1--3~mm across the 0.5~cm threshold (Section~\ref{sec:conclusion}).

\subsection{(H3) Architecture Ablations and Decoupled Self-Collision}

\begin{table}[t]
\centering
\caption{Architectural Ablations: Stance Contact, Exact Self-Collision, and Online CPU Latency}
\label{tab:ablation}
\footnotesize
\setlength{\tabcolsep}{2.3pt}
\renewcommand{\arraystretch}{0.86}
\resizebox{\columnwidth}{!}{%
\begin{tabular}{@{}lrrrrrr@{}}
\toprule
Variant / Ablation & \makecell[r]{Hard\\S/B} & \makecell[r]{Over\\(cm)} & \makecell[r]{WalkSl\\(cm/s)} & \makecell[r]{Sole T/Z\\($^\circ$/cm)} & \makecell[r]{Full SC\\(\%/$>$1\,cm)} & \makecell[r]{CPU\\P50 (ms)} \\
\midrule
GMR (Vanilla IK)~\cite{araujo2025gmr} & 1/1 & 9.56 & 24.99 & 9.53/1.82 & 7.73/469 & \best{3.4} \\
ROTO (Offline)$^\star$~\cite{liao2026roto} & 8/4 & 4.37 & 12.69 & 3.90/0.89 & 0.51/\best{0} & \emph{69.9}$^\star$ \\
Kinematic Base & 0/0 & 7.64 & 16.02 & \best{2.99/0.68} & 10.64/1,390 & 5.0 \\
Exec-Distill & 13/6 & 3.11 & 19.64 & 12.48/3.29 & 2.30/39 & 5.0 \\
Unfrozen Base & 6/6 & 5.24 & 14.66 & --- & --- & --- \\
+ ODE \& Tilt & 14/\best{11} & 2.44 & 11.01 & 5.67/1.94 & --- & --- \\
+ CL Geo \& Jac & 15/10 & 1.78 & 11.31 & 6.31/2.12 & --- & --- \\
+ FF--FB \& Contact Reg. & \best{16}/9 & \best{1.66} & 10.92 & 3.40/0.70 & 10.54/1,378 & 8.9 \\
Joint-SC (Shared MLP) & 15/9 & 2.26 & 14.47 & 4.34/1.07 & 4.16$^\ddagger$/5 & $\sim$9.3 \\
No-WM (+104.4k) & \best{17}/9 & \best{1.11} & 12.48 & 3.52/0.80 & 0.17/10 & 9.3 \\
$K{=}1$ (No Re-Anc.) & 12/7 & 1.87 & 14.29 & 3.58/0.78 & 0.16/11 & 9.3 \\
\rowcolor{oursrow}[0pt][0pt]\textbf{PhyRes (Ours)} & \best{16}/10 & 1.70 & \best{10.11} & 3.52/0.74 & \best{0.15/9} & 9.3 \\
\rowcolor{oursrow}[0pt][0pt]\textbf{PhyRes (3-seed)} & 15.3/10 & 2.16 & 11.5 & 3.24/0.73 & \best{0.14/8} & 9.3 \\
\bottomrule
\end{tabular}}
\vspace{1.5pt}
\parbox{\columnwidth}{\scriptsize Sole T/Z: sole tilt/height span; SC: self-collision ($^\ddagger$window SC; PhyRes \bmath{0.07\%/0 fr.}). CPU: 8-thread desktop CPU. $^\star$Offline SQP (ms/fr.).}
\end{table}

Table~\ref{tab:ablation} tests the design boundaries. Fine-tuning the backbone (Unfrozen Base) stalls at 6/33 passes: open-loop kinematic regularizers absorb 75\%--81\% of the gradient projection, and contact-Jacobian variance~\cite{suh2022differentiable} corrupts the physics signal. Adding critically damped filtering and pelvis tilt, closed-loop geometry and the 31-DoF Jacobian, and feedback with stance-contact regularization reaches 16/33 passes with flat stance contact ($3.40^\circ$/0.70~cm vs.\ $12.48^\circ$/3.29~cm for Exec-Distill), but inherits the base's self-collisions. Backpropagating self-collision into the shared balance MLP (Joint-SC) degrades both overhang and walking slip; its collision gradient is $10\times$ smaller than the balance gradient ($\|\nabla_{\mathrm{sc}}\| = 0.29$ vs.\ $\|\nabla_{\mathrm{mlp}}\| = 2.95$), so the two objectives compete on unequal terms. Freezing the balance head and tuning only 58 gains resolves the conflict: severe Hard-33 self-collisions drop by \textbf{99.3\%}, with no severe penetration inside scoring windows, while balance and stance contact are preserved. The learned gains are interpretable: heavy waist feedforward gains are attenuated (mean 0.35) to keep the CoM steady, while lighter arm and leg gains are amplified (1.35--1.68) for fast clearance.

\subsection{(H4) External-182 Generalization and Real-Time Deployment}

\begin{table*}[t]
\centering
\caption{External-182 Generalization (182 Rollouts, 60,476 Frames) and Paired Significance (91 Unique Recordings / 80 Actors)}
\label{tab:ext182}
\footnotesize
\setlength{\tabcolsep}{3.8pt}
\renewcommand{\arraystretch}{0.84}
\resizebox{\textwidth}{!}{%
\begin{tabular}{@{}lrrrrrrr@{}}
\toprule
Method (Full 182 Rollouts) & Comp.\ (/182) & \makecell[r]{1-Leg Over\\(cm) $\downarrow$} & \makecell[r]{1-Leg In\\(\%) $\uparrow$} & \makecell[r]{Slip\\(cm/s) $\downarrow$} & \makecell[r]{HumEE\\(cm) $\downarrow$} & \makecell[r]{Torque\\(N$\cdot$m) $\downarrow$} & \makecell[r]{Self-Col\\(\% / $>$1\,cm fr.) $\downarrow$} \\
\midrule
GMR (Vanilla IK)~\cite{araujo2025gmr} & \emph{181 (1 fall)} & 14.25 & 1.9 & 8.39 & \best{3.76} & \best{10.23} & 2.89 / 1,011 \\
ROTO (Offline SQP)$^\star$~\cite{liao2026roto} & \emph{181 (1 fall)} & 9.36 & 9.8 & 6.91 & 6.45 & 10.36 & 0.40 / \best{15} \\
Kinematic Base & 182 & 13.36 & 3.6 & 7.88 & 5.81 & 10.52 & 2.38 / 1,095 \\
Exec-Distill & 182 & 11.65 & 6.4 & 7.89 & 5.63 & 10.55 & 2.00 / 992 \\
Full-Distill & 182 & 10.37 & 8.3 & 7.37 & 5.77 & 10.88 & 2.74 / 1,249 \\
Classical CoM-IK & \emph{181 (1 fall)} & \best{4.27} & \best{41.2} & 11.36 & 13.19 & 13.22 & 1.69 / 334 \\
No-WM (+104.4k) & 182 & 7.26 & 20.6 & \best{6.35} & 5.79 & 10.96 & 0.26 / 20 \\
PhyRes w/o SC & 182 & 8.00 & 15.2 & 6.38 & 5.38 & 10.45 & 2.34 / 1,055 \\
\rowcolor{oursrow}[0pt][0pt]\textbf{PhyRes (Ours, seed~2026)} & \best{182} & 7.98 & 15.3 & 6.38 & 5.38 & 10.44 & 0.30 / 18 \\
\rowcolor{oursrow}[0pt][0pt]\bmath{PhyRes (3-seed $\mu{\pm}\sigma$)} & \best{182} & 8.02{\scriptsize$\pm$0.06} & 15.5{\scriptsize$\pm$0.4} & 6.58{\scriptsize$\pm$0.19} & 5.35{\scriptsize$\pm$0.15} & 10.49{\scriptsize$\pm$0.06} & \bmath{0.26{\scriptsize$\pm$.04} / 16.7{\scriptsize$\pm$1.2}} \\
\midrule
\multicolumn{8}{@{}l}{\textbf{Paired Significance Tests (PhyRes minus Baseline; External-182 aggregated to 91 unique recordings / 80 actors; 10,000 resamples)}} \\
\midrule
\multicolumn{2}{@{}l}{Comparison \& Metric} & $N_{\text{rec}}$ ($N_{\text{act}}$) & Paired $\Delta$ & 91-Rec 95\% CI & 80-Actor 95\% CI & Wilcoxon $p$ & Rec.\ Win \% \\
\midrule
\multicolumn{2}{@{}l}{\textbf{Ext-182 vs.\ GMR}: 1-Leg Over / Slip} & 54(53) / 91(80) & \bmath{$-6.24$ / $-2.01$} & \ci{-7.36}{-5.15} / \ci{-3.09}{-1.09} & \ci{-7.34}{-5.14} / \ci{-3.10}{-1.11} & $<0.001$ / $<0.001$ & 96.3 / 75.8 \\
\multicolumn{2}{@{}l}{\textbf{Ext-182 vs.\ GMR}: SC ($>$2\,mm, pp) / HumEE} & 91 (80) & \bmath{$-2.88$} / $+1.62$ & \ci{-4.34}{-1.59} / \ci{+1.35}{+1.91} & \ci{-4.38}{-1.61} / \ci{+1.36}{+1.91} & $<0.001$ / $<0.001$ & 34.1$^\S$ / 7.7 \\
\multicolumn{2}{@{}l}{\textbf{Ext-182 vs.\ GMR}: 1-Leg Inside (pp)} & 54 (53) & \bmath{$+14.80$} & \ci{+10.63}{+19.29} & \ci{+10.62}{+19.25} & $<0.001$ & 72.2 \\
\multicolumn{2}{@{}l}{\textbf{Ext-182 vs.\ ROTO$^\star$}: 1-Leg Over / Slip} & 57(55) / 91(80) & \bmath{$-1.24$ / $-0.52$} & \ci{-2.26}{-0.38} / \ci{-1.06}{-0.04} & \ci{-2.25}{-0.35} / \ci{-1.05}{-0.04} & $0.003$ / $0.007$ & 70.2 / 62.6 \\
\multicolumn{2}{@{}l}{\textbf{Ext-182 vs.\ Exec}: 1-Leg Over / Slip} & 54(52) / 91(80) & \bmath{$-3.48$ / $-1.51$} & \ci{-4.23}{-2.69} / \ci{-2.49}{-0.71} & \ci{-4.23}{-2.74} / \ci{-2.48}{-0.69} & $<0.001$ / $<0.001$ & 92.6 / 69.2 \\
\multicolumn{2}{@{}l}{\textbf{Ext-182 vs.\ Exec}: 1-Leg Inside (pp)} & 54 (52) & \bmath{$+10.20$} & \ci{+6.69}{+13.92} & \ci{+6.74}{+13.97} & $<0.001$ & 63.0 \\
\multicolumn{2}{@{}l}{\textbf{Ext-182 vs.\ Base}: 1-Leg Over / Slip} & 52(50) / 91(80) & \bmath{$-4.92$ / $-1.49$} & \ci{-5.92}{-3.98} / \ci{-2.36}{-0.72} & \ci{-5.95}{-4.00} / \ci{-2.36}{-0.75} & $<0.001$ / $<0.001$ & 98.1 / 73.6 \\
\multicolumn{2}{@{}l}{\textbf{Hard-33 vs.\ Exec} (5-Actor Clustered)} & 33 (5) & \bmath{Over $-1.41^*$, EE $-0.95^*$} & \multicolumn{2}{r}{Edit $-2.75^*$ \ci{-3.16}{-1.91}, AnkSmooth $-0.72^*$ \ci{-1.33}{-0.30}} & Over \ci{-2.51}{-0.08} & EE \ci{-1.34}{-0.25} \\
\bottomrule
\end{tabular}}
\vspace{1.5pt}
\parbox{\textwidth}{\scriptsize AnkSmooth: ankle smoothness. $^\S$62.6\% tie at 0.0\% SC; on colliding recordings, PhyRes cuts SC ($p{<}0.001$; $56\times$ fewer $>1$~cm fr.\ on seed~2026, $61\times$ on 3-seed mean). $^\star$Offline SQP (25.3~s/clip).}
\end{table*}

On External-182 (Table~\ref{tab:ext182}), PhyRes completes all rollouts across three seeds with tight cross-seed spread and $61\times$--$66\times$ fewer severe self-collisions than GMR and Kinematic Base. Paired tests over 91 recordings (80 unseen actors) show significant gains in overhang, inside-support time, and slip over GMR (at a modest cost in raw kinematic EE), Exec-Distill, and offline ROTO (where EE and self-collision also improve). No-WM's slightly lower overhang again comes with worse EE, stance tilt, and torque. Eager PyTorch inference runs at \textbf{9.3~ms P50} on 8 CPU threads (Kinematic Base 5.0~ms, residual +4.3~ms) and at 16.5~ms on a single thread, within the 20~ms budget; no safety fallback was triggered in over 85k evaluated frames.

\subsection{(H4) Zero-Shot Cross-Controller and Cross-Dataset Transfer}
\label{sec:cross}

\begin{table*}[t]
\centering
\caption{Zero-Shot Transfer to Three Unseen RL Controllers and Two Public Datasets (4,055 MuJoCo Rollouts)}
\label{tab:cross}
\scriptsize
\setlength{\tabcolsep}{11.5pt}
\renewcommand{\arraystretch}{0.78}
\resizebox{\textwidth}{!}{%
\begin{tabular}{@{}llrrrrrrrr}
\toprule
\multicolumn{10}{@{}l}{\textbf{(A) Zero-Shot Cross-Controller Transfer on Unseen Hard-33 \& Ordinary-40 (1,095 MuJoCo Rollouts; Frozen Retargeters)}} \\
\midrule
& & \multicolumn{5}{c}{\textbf{Unseen Hard-33 (Exact Scoring Window \& Full-Clip)}} & \multicolumn{3}{c}{\textbf{Unseen Ordinary-40}} \\
\cmidrule(lr){3-7}\cmidrule(lr){8-10}
Unseen Controller & Method & Strict (/33)$\uparrow$ & WinOut$\downarrow$ & WinIn(\%)$\uparrow$ & 1-Leg Ov$\downarrow$ & Slip$\downarrow$ & Comp.(/40)$\uparrow$ & 1-Leg Ov$\downarrow$ & WalkSl$\downarrow$ \\
\midrule
\multirow{5}{*}{\makecell[l]{\textbf{RGMT}\\{\scriptsize(Cross-Attn.\ Cmd.)}}}
& GMR (Vanilla) & 0 & 17.74 & 3.3 & 13.73 & 8.39 & 33 & 12.49 & 6.34 \\
& ROTO (Offline)$^\star$ & \best{4} & 12.36 & 14.2 & 7.47 & 5.27 & 33 & 6.87 & 4.32 \\
& Kinematic Base & 1 & 17.71 & 6.2 & 11.91 & 5.72 & \best{39} & 11.12 & 4.62 \\
& Exec-Distill & 1 & 13.12 & 4.2 & 9.95 & 5.20 & \best{39} & 9.58 & 4.37 \\
& \cellcolor{oursrow}\textbf{PhyRes (Ours)} & \cellcolor{oursrow}\best{4} & \cellcolor{oursrow}\best{10.28}$^\dagger$ & \cellcolor{oursrow}\best{14.8} & \cellcolor{oursrow}\best{6.76}$^\dagger$ & \cellcolor{oursrow}\best{4.70} & \cellcolor{oursrow}\best{39} & \cellcolor{oursrow}\best{6.51}$^\dagger$ & \cellcolor{oursrow}\best{3.76} \\
\addlinespace[0.8pt]
\multirow{5}{*}{\makecell[l]{\textbf{SONIC}\\{\scriptsize(GR00T Encoder)}}}
& GMR (Vanilla) & 0 & 15.62 & 0.0 & 12.48 & 12.35 & 35 & 12.66 & 12.81 \\
& ROTO (Offline)$^\star$ & 2 & 7.79 & 12.6 & 7.06 & 9.60 & 35 & 8.42 & 9.76 \\
& Kinematic Base & 0 & 12.72 & 3.1 & 10.64 & 9.93 & 38 & 11.56 & 10.18 \\
& Exec-Distill & 2 & 8.62 & 12.0 & 8.17 & 8.89 & \best{39} & 9.19 & 11.90 \\
& \cellcolor{oursrow}\textbf{PhyRes (Ours)} & \cellcolor{oursrow}\best{7} & \cellcolor{oursrow}\best{6.52}$^\dagger$ & \cellcolor{oursrow}\best{24.1} & \cellcolor{oursrow}\best{5.96}$^\dagger$ & \cellcolor{oursrow}\best{7.74}$^\dagger$ & \cellcolor{oursrow}38 & \cellcolor{oursrow}\best{7.88}$^\dagger$ & \cellcolor{oursrow}\best{8.16}$^\dagger$ \\
\addlinespace[0.8pt]
\multirow{5}{*}{\makecell[l]{\textbf{HoloMotion}\\{\scriptsize(KV-MoE Transf.)}}}
& GMR (Vanilla) & 0 & 14.65 & 0.0 & 11.71 & 12.29 & 33 & 11.47 & 14.17 \\
& ROTO (Offline)$^\star$ & \best{9} & \best{5.38} & \best{28.2} & 5.43 & 8.35 & 33 & 6.28 & 10.13 \\
& Kinematic Base & 1 & 14.16 & 2.7 & 9.87 & 10.12 & 38 & 9.94 & 11.26 \\
& Exec-Distill & 1 & 8.61 & 3.8 & 7.61 & 8.92 & \best{39} & 8.37 & 9.72 \\
& \cellcolor{oursrow}\textbf{PhyRes (Ours)} & \cellcolor{oursrow}8 & \cellcolor{oursrow}6.24$^\dagger$ & \cellcolor{oursrow}24.8 & \cellcolor{oursrow}\best{5.09}$^\dagger$ & \cellcolor{oursrow}\best{8.23} & \cellcolor{oursrow}\best{39} & \cellcolor{oursrow}\best{5.38}$^\dagger$ & \cellcolor{oursrow}\best{6.84}$^\dagger$ \\
\midrule
\multicolumn{10}{@{}l}{\textbf{(B) Zero-Shot Public Cross-Dataset Generalization Across All Four Controllers (2,960 MuJoCo Rollouts; 0 Training Frames Seen)}} \\
\midrule
& & \multicolumn{5}{c}{\textbf{SuperMimic (GPU MuJoCo + Exact 332-Pair SC)}} & \textbf{RGMT} & \textbf{SONIC} & \textbf{HoloMotion} \\
\cmidrule(lr){3-7}\cmidrule(lr){8-10}
Public Dataset & Method & Comp.$\uparrow$ & 1-Leg Ov$\downarrow$ & 1-Leg In$\uparrow$ & Slip / EE & SC (\%/$>$1cm)$\downarrow$ & Comp$\cdot$Ov/Sl & Comp$\cdot$Ov/Sl & Comp$\cdot$Ov/Sl \\
\midrule
\multirow{5}{*}{\makecell[l]{\textbf{AMASS-100}\\{\scriptsize(10 subsets, 36.4k)}}}
& GMR (Vanilla) & \best{95}/100 & 9.24 & 6.6 & 11.92/\best{5.83} & 29.23 / 8,117 & 89$\cdot$12.44/5.73 & 93$\cdot$10.54/\best{8.06} & 94$\cdot$10.61/8.85 \\
& ROTO (Offline)$^\star$ & 94/100 & \best{5.74} & 19.0 & 11.37/6.81 & 1.81 / 84 & 92$\cdot$\best{8.08}/\best{5.71} & 92$\cdot$\best{7.62}/8.34 & 94$\cdot$\best{7.11}/\best{8.62} \\
& Kinematic Base & 93/100 & 10.01 & 5.4 & 14.08/7.46 & 2.14 / 678 & 98$\cdot$13.22/7.26 & 93$\cdot$11.36/10.44 & 96$\cdot$11.58/10.55 \\
& Exec-Distill & 94/100 & 9.56 & 7.8 & 13.39/6.59 & 1.42 / 364 & \best{99}$\cdot$12.78/7.03 & \best{94}$\cdot$11.18/10.58 & \best{99}$\cdot$11.50/10.12 \\
& \cellcolor{oursrow}\textbf{PhyRes (Ours)} & \cellcolor{oursrow}90/100 & \cellcolor{oursrow}5.78$^\dagger$ & \cellcolor{oursrow}\best{21.0}$^\dagger$ & \cellcolor{oursrow}\best{10.51}$^\dagger$/7.42 & \cellcolor{oursrow}\best{0.48 / 42} & \cellcolor{oursrow}98$\cdot$8.95$^\dagger$/5.81 & \cellcolor{oursrow}93$\cdot$7.93$^\dagger$/8.69 & \cellcolor{oursrow}97$\cdot$7.45$^\dagger$/9.04 \\
\addlinespace[0.8pt]
\multirow{4}{*}{\makecell[l]{\textbf{LAFAN1-60}\\{\scriptsize(5 subj., 24.0k)}}}
& GMR (Vanilla) & \best{54}/60 & 7.74 & 15.0 & 13.60/\best{5.55} & 2.95 / 569 & 56$\cdot$8.79/5.94 & 49$\cdot$9.25/12.17 & 54$\cdot$9.05/11.11 \\
& Kinematic Base & 53/60 & 10.31 & 8.8 & 15.90/5.81 & 0.27 / 28 & 56$\cdot$12.32/7.38 & 52$\cdot$10.77/11.35 & 57$\cdot$11.71/11.42 \\
& Exec-Distill & 52/60 & 10.40 & 7.5 & 16.09/5.68 & 0.38 / 70 & 56$\cdot$12.37/7.32 & 52$\cdot$11.18/12.71 & \best{58}$\cdot$11.98/11.80 \\
& \cellcolor{oursrow}\textbf{PhyRes (Ours)} & \cellcolor{oursrow}53/60 & \cellcolor{oursrow}\best{6.75}$^\dagger$ & \cellcolor{oursrow}\best{21.1}$^\dagger$ & \cellcolor{oursrow}\best{11.66}$^\dagger$/6.13 & \cellcolor{oursrow}\best{0.03 / 3} & \cellcolor{oursrow}\best{57}$\cdot$\best{8.29}$^\dagger$/\best{5.49}$^\dagger$ & \cellcolor{oursrow}\best{54}$\cdot$\best{8.23}$^\dagger$/\best{10.67}$^\dagger$ & \cellcolor{oursrow}57$\cdot$\best{8.10}$^\dagger$/\best{9.73}$^\dagger$ \\
\bottomrule
\end{tabular}}
\vspace{1.0pt}
\parbox{\textwidth}{\scriptsize Overhang/EE in cm, slip in cm/s, inside/SC in \%. $^\dagger$Paired Wilcoxon $p<0.05$ vs.\ all 3 causal baselines (1-leg overhang $p<0.01$ across all cells). $^\star$Offline SQP (25.3~s/clip, 69.9~ms/fr., SMPL-X only; N/A on BVH LAFAN1-60).}
\end{table*}

Does a residual learned through one controller's world model overfit to that controller? We evaluate the frozen retargeters zero-shot under three independently trained whole-body RL controllers with distinct architectures and observation spaces: RGMT~\cite{ma2026rgmt}, which aggregates a reference-command window through dynamics-conditioned cross-attention; SONIC~\cite{luo2025sonic}; and HoloMotion~\cite{holomotion2026}, a KV-cache mixture-of-experts Transformer. We also use two public datasets never seen in training: AMASS-100~\cite{mahmood2019amass} (10 subsets, excluding SOMA) and LAFAN1-60~\cite{harvey2020lafan1} (60 upright 8~s clips).

\textbf{Gains transfer.} Across the three unseen controllers (Table~\ref{tab:cross}A, 1,095 rollouts), PhyRes multiplies Hard-33 strict passes $3.5\times$--$8\times$ over causal baselines, cuts single-leg overhang by 32\%--57\%, lowers everyday walking slip on every controller, and exceeds offline ROTO in everyday completion. On AMASS-100 and LAFAN1-60 (Table~\ref{tab:cross}B, 2,960 rollouts), PhyRes ranks first among causal methods in single-leg overhang in all \textbf{8/8} dataset--controller cells and reduces severe self-collisions $\approx 190\times$ relative to GMR, whereas Exec-Distill falls below Kinematic Base on every controller on LAFAN1-60.

\textbf{Why the correction transfers.} Moving from SuperMimic, which observes the full root position, to root-position-free controllers (SONIC, RGMT) raises \emph{every} method's absolute overhang, including model-free GMR. The improvement of PhyRes over Kinematic Base, however, is nearly controller-invariant ($-3.4$ to $-4.3$~cm on AMASS-100; $-6.2$ to $-7.9$~cm on Hard-33). This is consistent with Observation~1: all four controllers are trained on the same robot model with identical joint-level PD gains, and sag is set largely by this shared mass distribution and joint compliance rather than by the high-level policy, so a correction learned through one controller carries over to the others.

\subsection{(H4) Real-Robot Validation}
\label{sec:hardware}

\begin{table}[t]
\centering
\caption{Zero-Shot Hardware Validation (50~Hz Telemetry, 18 Trials, Two Unseen Controllers)}
\label{tab:hardware}
\footnotesize
\setlength{\tabcolsep}{2.4pt}
\renewcommand{\arraystretch}{0.88}
\resizebox{\columnwidth}{!}{%
\begin{tabular}{@{}llrrrrrr}
\toprule
Clip (Setup) & Method & Comp. & \makecell[r]{Ov\\(cm) $\downarrow$} & \makecell[r]{Hold\\(s) $\uparrow$} & \makecell[r]{SoleT\\($^\circ$) $\downarrow$} & \makecell[r]{$\tau_{\mathrm{RMS}}$\\(N$\cdot$m) $\downarrow$} & \makecell[r]{$\omega_{\max}$\\(rad/s) $\downarrow$} \\
\midrule
\multirow{2}{*}{\textbf{RGMT Kick} (Free)}
& GMR & 3/3 & 8.51{\scriptsize$\pm$.37} & 1.32 & 4.97 & 8.39{\scriptsize$\pm$.34} & 3.93 \\
& \cellcolor{oursrow}\textbf{PhyRes} & \cellcolor{oursrow}\best{3/3} & \cellcolor{oursrow}\best{4.68}{\scriptsize$\pm$.19} & \cellcolor{oursrow}\best{2.10} & \cellcolor{oursrow}\best{4.28} & \cellcolor{oursrow}\best{7.34}{\scriptsize$\pm$.10} & \cellcolor{oursrow}\best{1.77} \\
\addlinespace[1.0pt]
\multirow{3}{*}{\textbf{SONIC Bal.\,1}}
& GMR (Teth.) & \emph{0/1 (fall)} & 12.19 & 1.34 & 12.04 & 9.72 & 3.11 \\
& \cellcolor{oursrow}\textbf{PhyRes (Teth.)} & \cellcolor{oursrow}\best{3/3} & \cellcolor{oursrow}\best{1.36}{\scriptsize$\pm$.08} & \cellcolor{oursrow}\best{1.59} & \cellcolor{oursrow}\best{5.30} & \cellcolor{oursrow}\best{9.14}{\scriptsize$\pm$.10} & \cellcolor{oursrow}\best{1.79} \\
& \cellcolor{oursrow}\textbf{PhyRes (Free)} & \cellcolor{oursrow}\best{4/4} & \cellcolor{oursrow}1.82{\scriptsize$\pm$.52} & \cellcolor{oursrow}\best{1.75} & \cellcolor{oursrow}6.90 & \cellcolor{oursrow}9.60{\scriptsize$\pm$.22} & \cellcolor{oursrow}2.42 \\
\addlinespace[1.0pt]
\multirow{2}{*}{\textbf{SONIC Bal.\,2} (Teth.)}
& GMR (Teth.) & \emph{0/1 (fall)} & 15.70 & 1.32 & 13.67 & 9.51 & 3.65 \\
& \cellcolor{oursrow}\textbf{PhyRes (Teth.)}$^\dagger$ & \cellcolor{oursrow}\best{2/2} & \cellcolor{oursrow}\best{11.07} & \cellcolor{oursrow}\best{2.12} & \cellcolor{oursrow}\best{11.20} & \cellcolor{oursrow}10.58 & \cellcolor{oursrow}\best{3.32} \\
\bottomrule
\end{tabular}}
\vspace{1.0pt}
\parbox{\columnwidth}{\scriptsize Reconstructed via robot FK from 50~Hz encoders, IMU, and motor effort (17 tabulated + 1 untethered Bal.\,2 trial = 18). Free: untethered. $^\dagger$Tether-supported: both methods lean on the safety tether; the single untethered PhyRes Bal.\,2 trial lost balance at frame 238/307; an untethered GMR attempt fell shortly after leg lift (video only, no telemetry).}
\end{table}

\begin{figure}[t]
  \centering
  \includegraphics[width=\columnwidth]{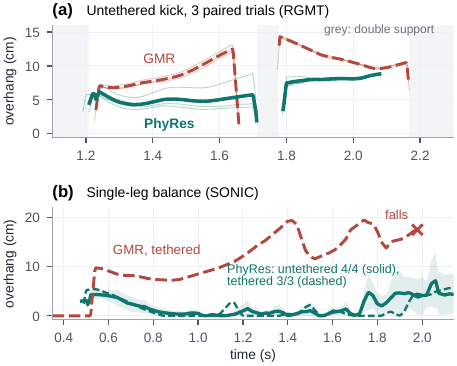}
  \caption{Real-robot overhang from 50~Hz encoders and IMU. (a)~Untethered kick under RGMT (3 paired trials; thin: trials, thick: mean): PhyRes roughly halves overhang in both single-leg phases; grey bands and gaps mark double support. (b)~Single-leg balance under SONIC: tethered and untethered PhyRes trials coincide near 0--2~cm, while tethered GMR diverges to 19.5~cm and falls ($\times$).}
  \label{fig:traces}
\end{figure}

We deploy frozen PhyRes and GMR zero-shot on the physical 29-DoF humanoid under the unseen RGMT and SONIC controllers with identical PD gains, over 18 trials (Figs.~\ref{fig:teaser} and~\ref{fig:traces}, Table~\ref{tab:hardware}, supplementary video). On untethered RGMT kicks (3 alternating pairs), PhyRes reduces overhang by \textbf{45\%}, extends single-leg hold time by 59\% without early touchdowns, lowers motor torque RMS by 12.5\%, and halves peak trunk angular velocity. On SONIC Balance~1, GMR falls into the harness, whereas PhyRes completes \textbf{7/7 trials}, 3/3 under a slack tether and \textbf{4/4 untethered}; tethered and untethered runs follow the same 0--2~cm overhang trace (Fig.~\ref{fig:traces}b), so balance is self-sustained rather than harness-assisted. On the harder Balance~2, GMR collapses immediately, while PhyRes completes 2/2 trials only with tether support, visibly leaning on the tether; untethered, neither method completes the clip: PhyRes loses balance at frame 238 of 307, and an untethered GMR attempt falls shortly after lifting the leg (supplementary video). Even with the tether, PhyRes keeps the CoM closer to the foot than GMR (11.07 vs.\ 15.70~cm mean overhang). We therefore do not count Balance~2 as evidence of self-sustained balance. Each GMR configuration that fell was run once to avoid hardware damage, so the hardware comparison is qualitative for GMR and quantitative for PhyRes.

\section{LIMITATIONS AND CONCLUSION}
\label{sec:conclusion}

Hardware validation covers single-leg tasks on one humanoid with tether support on the hardest clip, where neither method balances unaided, and few GMR trials; multi-morphology transfer and live human-in-the-loop teleoperation remain future work. Clearing deep arm-in-chest penetrations can shift the CoM by 1--3~mm and push a few borderline clips across the 0.5~cm threshold under $+20$~ms delay. High-momentum stumbles and airborne twists require reactive stepping, which a pose residual cannot provide, and long choreographies still show cross-seed variance. Training requires a differentiable world model of one controller, although the learned correction transfers to others.

We began with a robot that falls from a perfectly balanced command. The answer is that, under a compliant controller, a kinematically balanced command is not an executable one. Retargeting for the controller rather than the pose, i.e., learning commands that are deliberately pre-compensated against sag, yields a lightweight, causal, controller-agnostic correction that improves balance, contact, and self-collision safety in simulation and on real hardware without retraining either the kinematic prior or the controller.

\bibliographystyle{IEEEtran}
\bibliography{references}

\end{document}